\documentclass[letterpaper, 10 pt, conference]{ieeeconf}  

\IEEEoverridecommandlockouts                              

\newcommand{\A}{\mathcal{A}}
\newcommand{\C}{\mathcal{C}}
\newcommand{\D}{\mathcal{D}}

\newcommand{\calS}{\mathcal{S}}
\newcommand{\M}{\mathcal{M}}

\newtheorem{remark}{Remark}

\usepackage{algorithm, algpseudocode}
\usepackage{amsmath, amssymb}
\usepackage{booktabs}
\usepackage{cite}
\usepackage{float}
\usepackage{hyperref}
\usepackage{mathtools, multirow}
\usepackage{xcolor}

\title{\LARGE \bf
Recency Decayed Prioritization \\ for Context Estimation in Contextual MDPs
}

\author{Param Budhraja\textsuperscript{1}, Aditya Gangrade\textsuperscript{2}, Alex Olshevsky\textsuperscript{$\dagger$,3}, Venkatesh Saligrama\textsuperscript{$\dagger$,4}
\thanks{ 
Under review for ACC 2027.
\textsuperscript{$\dagger$}Equal advising}
\thanks{\textsuperscript{1}Param Budhraja is with Department of Electrical and Computer Engineering,
        Boston University, Boston, MA 02215, USA {\tt \small paramb@bu.edu}}
\thanks{\textsuperscript{2}Aditya Gangrade is with Department of Electrical and Computer Engineering,
        Boston University, Boston, MA 02215, USA {\tt \small gangrade@bu.edu}}
\thanks{\textsuperscript{3}Alex Olshevsky is Faculty of Electrical and Computer Engineering, Systems Engineering, 
        Boston University, Boston, MA 02215, USA {\tt \small alexols@bu.edu}}
\thanks{\textsuperscript{4}Venkatesh Saligrama is Faculty of Electrical and Computer Engineering, Systems Engineering, 
        Boston University, Boston, MA 02215, USA {\tt \small srv@bu.edu}}
}

\begin{document}

\maketitle
\thispagestyle{empty}
\pagestyle{empty}

\begin{abstract}

Deploying reinforcement learning policies in the real world requires adapting to environments whose dynamics vary with external conditions. We model this using the contextual Markov Decision Process (cMDP) framework, in which a family of environments is indexed by a low-dimensional context that is unobserved at deployment. The standard approach pairs a ``universal policy", trained with access to the true context, with a context estimator that infers the context from the observed state-action history. The estimator is trained on a buffer filled over several rounds by progressively more accurate estimators, so transitions collected early are drawn from a state-action distribution far from the one encountered at deployment; sampling the buffer uniformly therefore spends the limited capacity of the estimator on stale data. We instead prioritize experiences, along two complementary notions of informativeness: the \emph{difficulty} of a transition, measured by the error the estimator currently makes on it, and its \emph{recency}, measured by the number of rounds elapsed since it was collected. Combining the two yields Recency Decayed Prioritization (RDP), which discounts a transition geometrically in its age rather than discarding old data outright, so that the diversity early rounds provide is retained. Across six Gym and Brax environments and three capacity-matched estimator architectures, prioritization lowers the worst-case robustness gap relative to uniform sampling in every case: by 35 percentage points for the feedforward estimator and by 3--4 percentage points for the recurrent ones.

\end{abstract}

\section{INTRODUCTION}

Reinforcement learning (RL) has succeeded across a wide range of domains: it attains superhuman performance on Atari games \cite{mnih2013playing}, and in robotic control it earns returns \cite{Lillicrap2015ContinuousCW} as good as those of planning algorithms on the MuJoCo benchmark \cite{todorov2012mujoco}. These results say little, however, about how a trained policy fares on environments it has not seen, since in each of them the training and test environments are identical. 
This work studies that question in the setting of Adaptive RL, where the learner trains on a set of environments drawn from a distribution and must then adapt, at test time, to an unseen environment drawn from the same distribution. Adaptation of this kind is what deployment demands, as the dynamics an agent meets in the real world shift with fluctuating external conditions, and it is equally what carrying a policy from simulation over to hardware requires. 

Both demands describe the same formal situation: the agent faces not a single environment but a family of them, and must work out which member of the family it has been placed in. The Markov Decision Process (MDP), the standard model for sequential decision making, fixes its dynamics once and for all and so describes only one such environment. The Contextual MDP (cMDP) \cite{hallak2015contextual} supplies the missing degree of freedom, gathering the external conditions that govern the dynamics into a \emph{context}. Informally, a cMDP is a family of MDPs $\M(c)=(\calS,\A,p(s'|s,a,c),r(s,a))$ indexed by a context $c\in\C$: its members share a state space, an action space and a reward function, and differ only in their transition dynamics, which the context determines. A fixed context thus singles out one environment, and a distribution over contexts describes the population of environments the agent must handle. Our goal is to train a policy that adapts to $c$. The difficulty is one of observability rather than of modeling: the ground-truth context is available during training, but at deployment it is hidden, and the policy has nothing to go on but the trajectory it has generated so far.

This suggests splitting the problem in two \cite{yu2017uposi}: given the state and the true context, choose the optimal action; and given the state-action history, estimate the context. The first half is the \emph{universal policy}, a map $K:\C\to\Pi$ into the space $\Pi$ of policies, returning for each context a policy that is optimal on the corresponding environment. The second half is the \emph{context estimator} $\phi$, which turns the trailing window of state-action pairs into an estimate $\hat{c}_{t} = \phi(s_{t:t-\tau}, a_{t-1:t-\tau})$. Composing the two gives the adaptive policy $\pi=K(\hat{c}_t)$, which runs on the estimate that stands in for the context deployment withholds. The estimator is trained in rounds: each round updates $\phi$ on all the data gathered so far, then collects more by rolling out the adaptive policy the updated estimator induces. Alternating in this way is what makes the later rounds worth collecting, since an estimator that errs produces trajectories carrying the very mismatch $\hat{c}_t\neq c$ that $\phi$ must resolve once deployed. 


Collecting data in rounds, however, leaves the buffer stratified by age. The trajectories of the latest round were produced by the most accurate estimator available and so lie closest to the distribution that will be met at deployment, whereas those of the first rounds were produced by crude estimators and drift further from it with every round that passes. Sampling the buffer uniformly ignores this structure and spends the limited capacity of the estimator on stale data. We therefore ask which experiences the estimator should be trained on preferentially, and what makes one more informative than another. Our contributions are as follows:
\begin{enumerate}
    \item We propose Recency Decayed Prioritization (RDP), which samples a transition with probability proportional to a priority built from two complementary notions of informativeness: its \emph{difficulty}, the error the current estimator makes on it, and its \emph{recency}, through a factor that decays geometrically in the number of rounds since the transition was collected. The decay fades early rounds out of the effective training distribution instead of discarding them, so the diversity they supply is retained.
    \item We evaluate RDP on six Gym and Brax environments with three capacity-matched context estimators, an MLP, an LSTM and a GRU, measuring the worst-case robustness gap against the universal policy supplied with the true context. RDP lowers the average gap for all three architectures, by 35 percentage points for the MLP and by 3--4 percentage points for the recurrent estimators.
    \item We ablate the two notions against each other, and find that which one is the more useful signal depends on the architecture: recency is the better of the two for the recurrent estimators, which read a trajectory sequentially and are therefore sensitive to the policy that generated it, whereas difficulty is better for the MLP, which sees a fixed-length window and is largely indifferent to its age. The three non-uniform strategies nevertheless remain close to one another relative to their distance from uniform sampling, so what matters most is that transitions be prioritized at all.
\end{enumerate}

\section{RELATED WORKS}
\textbf{Benchmarks for generalization.} Progress on generalization in RL has been driven in large part by benchmarks built on procedural generation. In OpenAI ProcGen \cite{cobbe2020leveraging}, each environment instance is produced by a pseudo-random procedure seeded by the user; Alchemy \cite{wang2021alchemy}, MazeExplorer \cite{Harries2019MazeExplorerAC}, and MetaDrive \cite{li2022metadrive} follow the same design. Because the seed exposes only indirect control over the generated instance, the variability across environments in these benchmarks cannot be specified or measured directly, which limits how precisely generalization can be evaluated. The CARL benchmark \cite{benjamins2021carl,benjamins2023contextualize} used in this work removes this obstacle by exposing the individual physical parameters of each environment, so that the train and test distributions, and hence the context, are specified explicitly.

\textbf{Zero-shot RL and invariance.} Adaptive RL shares its objective with zero-shot RL: train on one set of environments and perform well on a disjoint set. The two settings differ in what the policy is allowed to rely on. Adaptive RL assumes a meaningful low-dimensional context and exploits it, whereas zero-shot RL makes no such assumption. Much of the zero-shot literature therefore pursues the opposite strategy and seeks features that are \emph{invariant} to the variation across environments. One such approach learns an invariant representation and trains the policy on top of it \cite{sonar2021invariant}; another trains an ensemble of policies on subsets of the training domain and deploys the mean policy of the ensemble on unseen tasks \cite{bertran2020instance}. The resulting policies are deliberately insensitive to environment variation; ours is instead designed to adapt to it. The trade-off is that an adaptive policy pays off only to the extent that the context can be identified at test time.

\textbf{Context-conditioned policies.} Closer to our setting are methods that condition the policy on an estimate of the hidden environment parameters. Rapid Motor Adaptation \cite{kumar2021rma} uses a context estimator to condition a locomotion policy for sim-to-real transfer on legged robots; it conditions on a learned encoding of the context, whereas we condition the policy on the context itself. VariBAD instead trains a variational auto-encoder whose latent variable predicts the past and future trajectory, and conditions the policy on that latent \cite{zintgraf2020varibad}. Our context estimator only has to solve a regression problem, while their auto-encoder must learn a distribution, which is a harder task; in exchange, their method applies to the more general setting in which no ground-truth context is available. For a broader survey of zero-shot RL we refer the reader to \cite{kirk2023survey}.


\textbf{Prioritized and recency-biased replay.} The idea of ordering updates by how much they are expected to change the value function originates in prioritized sweeping, which schedules backups in model-based planning by the magnitude of the value change they propagate \cite{moore1993prioritized,andre1997generalized}; small backups later made this scheme practical by decoupling the cost of a backup from the number of successor states \cite{van2013planning}. Prioritized experience replay carries the idea into model-free deep RL, sampling transitions with probability proportional to a power of their absolute TD error and correcting the resulting sampling bias with importance weights \cite{schaul2016prioritizedexperiencereplay}; our estimator update in Algorithm~\ref{alg: train estimator} inherits this machinery.

A second line of work asks not which transitions are most informative but how old they should be. Replay buffer capacity is shown to be a consequential hyperparameter, with large buffers degrading performance, and Combined Experience Replay counteracts this by appending the most recent transition to every sampled batch \cite{zhang2017deeper}. Emphasizing Recent Experience draws its mini-batches from progressively shrinking windows of the newest data, so that recent transitions are favored without older ones becoming unreachable \cite{wang2019ere}. Pulling the two factors apart, replay capacity and the age of the oldest retained data are found to act independently, and the benefit of a larger buffer is shown to depend on the use of $n$-step returns \cite{fedus2020fundamentals}.

\textbf{Prioritization in supervised learning.} Because our context estimator is trained by regression, the closest analogues of difficulty prioritization lie outside RL. Online hard example mining selects, within each batch, the examples on which the current model incurs the highest loss \cite{shrivastava2016ohem}, and online batch selection ranks the training set by its most recent loss values and samples with a probability that decays exponentially in that rank \cite{loshchilov2015onlinebatch}. Importance sampling supplies the justification for such schemes: sampling in proportion to a bound on the per-sample gradient norm reduces the variance of the stochastic gradient, and the resulting bias is removed by reweighting \cite{katharopoulos2018importance}. All of these methods, however, operate on a fixed training set, where the current loss is the only evidence available about how much an example still has to teach. Our buffer grows across rounds and is filled by a policy that is itself still improving, so an example's age is a second source of such evidence, and one that its loss does not supply.

Our setting sits between these two literatures and inherits the difficulty of neither in isolation. As in supervised learning, the context estimator solves a regression problem against ground-truth targets that never move; as in reinforcement learning, its training data is a replay buffer filled by an evolving policy. The two priority signals follow from this combination. Difficulty prioritization plays the role of the TD error, but measures the estimator's context-prediction error instead. Recency prioritization favors trajectories gathered under more accurate estimators by decaying a transition's priority geometrically in its age, so that early rounds are down-weighted rather than discarded and the diversity they provide is retained.

\section{PROBLEM STATEMENT}
In this section, we give a formal definition of the cMDP framework and define the scope of the problem considered in this work. A cMDP is defined to be a tuple $(\C, \calS, \A, \M(c), \D)$ where $\C$ is the context space, $\calS$ is the state space, $\A$ is the action space, $\M$ maps context $c$ to the MDP $\M(c) = (\calS, \A, p(s'|s,a,c), r(s,a), \rho)$ where $p(s'|s,a,c)$ is the probability of transitioning from state $s$ to state $s'$ given you take action $a$ and the context is $c$, the reward function is denoted by $r(s,a)$ and the initial state distribution by $\rho$, and $\D$ is the distribution over context space $\C$. Note that in the above formulation the transition probability depends on context. In general, the reward function $r(\cdot)$ and the initial state distribution $\rho$ may also depend on context. The advantage of this formulation is that it allows us to give precise definition of the train and test set of environments.  

The goal of the learner is, given a set of contexts, to learn a policy that has the best worst-case performance. Furthermore, the learner has access to the ground-truth context during training but not during inference. Formally, let $C_{tr}$ be a set of contexts drawn from the distribution $\D$ of cMDP $(\C, \calS, \A, \M(c), \D)$. The policy trained on this set $C_{tr}$ is denoted by $\pi_{tr}$. Define value function as 
\begin{equation*}
    J^{\pi, c} = E_{\pi, \rho} \left[\sum_{t=0}^\infty \gamma^t r(s_t, a_t) \right],
\end{equation*}
where $\gamma$ is the discount factor, $E_{\pi, \rho} [\cdot]$ indicates that action is taken according to policy $\pi$ and the initial state $s_0$ is drawn from distribution $\rho$. Note that context affects $J^{\pi, c}$ through the transition probability $p(s'|s,a,c)$. The goal of the learner is to find policy $\pi^*$ such that
\begin{equation*}
    \pi^* = \arg \max_{\pi_{tr}} \min_{c\in\C} \; J^{\pi_{tr}, c}.
\end{equation*} 

\section{MAIN METHOD}
In this section, we describe the training procedure for the universal policy and the context estimator. Our starting point is the observation that a cMDP can be read as a Partially Observable MDP (POMDP) \cite{jaakkola1994reinforcement}. Recall that a POMDP is a triple $(\M, \mathcal{Z}, \mathcal{O})$, where $\M$ is the underlying MDP, $\mathcal{Z}$ is the observation space and $\mathcal{O}$ is the observation function. Taking the state space of the underlying MDP to be $\calS\times\C$, the observation space to be $\mathcal{Z}:=\calS$ and the observation function to be $\mathcal{O}(s,c)=s$, a cMDP is seen to be the special case of a POMDP in which the unobservable component of the state $(s,c)$ is held fixed for the duration of an episode. This reading motivates our decomposition of the problem into a universal policy, which acts on the full state $(s,c)$, and a context estimator, which recovers the hidden component $c$ from the observable history.

The POMDP view also dictates how the universal policy is trained. The augmented state $z_t:=[s_t,c]$ is sufficient for optimal control, so the universal policy $K$ can be learned by running any off-the-shelf RL algorithm on $z_t$, with $K(c)$ denoting the policy it induces on the environment $\M(c)$. 
The only additional requirement is that the context be varied over the course of training, so that $K$ is exposed to the entire training set rather than to a single environment. Here we draw a fresh context from $C_{tr}$ at the start of every episode, although other schemes such as curriculum learning \cite{bengio2009curriculum} could be used in its place.

\begin{algorithm*}
    \caption{Training context estimator with Recency Decayed Prioritization}
    \begin{algorithmic}
        \State \textbf{Input:} Universal policy $K$, training context set $C_{tr}$, hyperparameters $\mu, \nu, \epsilon, \lambda$, learning rate $\eta$.
        \State Initialize data buffer $B$, estimator $\phi_\theta$ with weights $\theta_0$, transition priorities $p$.
        \For{$i=1, 2, \dots,$}
        \For{$j=1,2,\dots$} \Comment{Data collection loop}
        \State Choose context $c\in C_{tr}$ and initialize MDP $\M(c)$.
        \If{$i=1$} \Comment{Choose the collection policy}
        \State Set $\pi_{use} = K(c)$.
        \Else
        \State Set $\pi_{use} = K(\phi_{\theta_{i-1}})$.
        \EndIf
        \State Collect an episode length trajectory $H\!:=\!\{s_t,a_t\}_{t=1}^T$ on $\M(c)$ using $\pi_{use}$. \Comment{Collect $T$ timesteps}
        \State Add $(H,c)$ to data buffer $B$, tagging its transitions with round $i$ and maximum priority.
        \EndFor
        \For{$k=1,2,\dots$} \Comment{Prioritized update loop}
        \State Sample transition $k \sim P(k)=p_k / \sum_s p_s$.
        \State Compute importance weight $w_k=(N\cdot P(k))^{-\nu}/\max_s w_s$.
        \State Compute error $\delta_k=\|\phi_{\theta}(s_{t:t-\tau}, a_{t-1:t-\tau}) - c\|^2$.
        \State Update priority $p_k \leftarrow (\delta_k^{\mu/2}+\epsilon)\,(1-\lambda)^{\,i-r_k}$, where $r_k$ is the round in which transition $k$ was collected.
        \State Accumulate weight change $\Delta \leftarrow \Delta + w_k \nabla_\theta \delta_k$.
        \EndFor
        \State Update weights $\theta_{i+1} \leftarrow \theta_i + \eta \Delta$, reset $\Delta=0$.
        \EndFor
    \end{algorithmic}
    \label{alg: train estimator}
\end{algorithm*}


The universal policy acts on the true context, which is unavailable at test time, and so the second half of the decomposition is a context estimator $\phi$ that supplies a surrogate $\hat{c}_t$ in its place. What the estimator has to work with is the history observed so far on the current episode. Since the context is fixed within an episode, every transition carries evidence about it, and the estimate can be refined as the episode unfolds. We therefore take $\phi$ to map the trailing window of $\tau$ state-action pairs $(s_{t:t-\tau}, a_{t-1:t-\tau})$ to the estimate $\hat{c}_t$. Truncating the history at $\tau$ steps, however, discards the evidence in the earlier pairs $(s_{t-\tau:0}, a_{t-\tau-1:0})$, and widening the window to the full episode is impractical: the input dimension, and with it the size of the estimator, grows with the episode length. What is needed instead is a summary statistic of the discarded history. This is precisely what the hidden state of a recurrent neural network (RNN) provides, and so we take $\phi$ to be an RNN: at each step it combines the current observation with the hidden vector carried over from the previous step, which, if training is successful, encodes the earlier state-action pairs in a fixed number of dimensions. 

The ground-truth context is available during training, and so the estimator can be learned by plain supervised regression. The training data is a buffer $B$ of trajectories $H=\{s_t,a_t\}_{t=1}^T$, each labeled with the context $c$ of the environment on which it was generated. Since the estimator emits an estimate at every timestep, a single labeled trajectory supplies $T$ training examples that share one label.
Writing $\theta$ for the weights of the estimator, the training objective is
\begin{equation*}
    \min_{\theta} \; \sum_{(H,c)\in B} \ell(\phi_\theta, H, c),
\end{equation*}
where the loss incurred on a single labeled trajectory is
\begin{equation*}
    \ell(\phi_{\theta}, H, c) = \sum_{t=1}^T \|\phi_{\theta}(s_{t:t-\tau}, a_{t-1:t-\tau}) - c\|^2,
\end{equation*}
where $s_{t<0}, a_{t<0}$ are set to zero so that the loss is well defined at the start of an episode. Each term is the squared Euclidean distance between the true context $c$ and the estimate $\hat{c}_t = \phi_{\theta}(s_{t:t-\tau}, a_{t-1:t-\tau})$, and we minimize the objective by stochastic gradient descent. 

It remains to specify how the buffer $B$ is filled, and here the two halves of the decomposition become coupled. We collect data in rounds. In the first round we roll out the policy $\pi = K(c)$, the universal policy supplied with the true context; in every subsequent round $i>1$ we roll out $\pi = K(\phi_{\theta_{i-1}})$, the universal policy supplied with the estimator learned in the previous round. 
Switching the collection policy after the first round is what makes the later rounds worthwhile. Were we to stop after a single round, the estimator would be trained on data of a very particular kind: trajectories in which the context driving the policy always agrees with the context of the environment. At test time this agreement is exactly what fails, as the policy $K(\hat{c}_t)$ acts on an estimate while the environment $\M(c)$ runs on the true context. An estimator trained on round-one data alone is thus asked to resolve states it has never been shown, and its own errors are what produce those states. Rolling out the previous round's estimator closes this gap: the trajectories it generates carry precisely the mismatch $\hat{c}_t \neq c$ that the estimator will face once deployed, and as the estimator improves over the rounds the collection distribution moves closer to the one encountered at test time.

The multi-round procedure, however, comes at a cost. The trajectories gathered in the early rounds are collected with crude estimators, so the state-action distribution they induce drifts further from the one the final estimator must handle with every additional round. Training on the buffer uniformly therefore spends the limited capacity of the estimator on stale data. A natural remedy is to sample unevenly, and prioritize the transitions that are most informative for the current estimator. We consider two complementary notions of informativeness: the difficulty of a transition, measured by the error the estimator currently makes on it, and its recency, measured by the number of rounds elapsed since it was collected. Combining the two yields the Recency Decayed Prioritization (RDP) scheme of Algorithm \ref{alg: train estimator}. 
RDP samples a transition with a frequency that grows with its priority, and a transition has high priority when it is both difficult and recent. Difficulty is measured by the error the estimator currently makes on the transition. For transition $k$ the estimator $\phi_\theta$ incurs the error $\delta_k = \|\phi_{\theta}(s_{t:t-\tau}, a_{t-1:t-\tau}) - c\|^2$. Recency is measured by the age $i - r_k$ of the transition, where $i$ is the current round and $r_k$ is the round in which $k$ was collected. The priority of transition $k$ is the product of the two terms,
\begin{align*}
    p_k = \left(\delta_k^{\mu/2} + \epsilon\right)(1-\lambda)^{\,i-r_k},
\end{align*}
and transition $k$ is drawn with probability proportional to its priority,
\begin{align*}
    P(k) = \frac{p_k}{\sum_s p_s}.
\end{align*}
Since $\delta_k^{\mu/2} = (\sqrt{\delta_k})^{\mu}$ and $\sqrt{\delta_k}$ is the prediction error itself, the exponent $\mu$ determines how strongly the difficulty of a transition affects its priority. The constant $\epsilon$ is a small positive number that keeps the priority of a perfectly predicted transition from vanishing, and $\lambda \in (0,1)$ is the per-round decay rate. The sampling probability is monotonic in a transition's priority and remains strictly positive for every transition in the buffer, so even the lowest priority transition is still visited. The decay factor discounts a transition geometrically in its age, so the data collected by the early, inaccurate estimators fades out of the effective training distribution as the rounds progress rather than being discarded outright. The limiting cases are instructive. Setting $\lambda = 0$ leaves priorities blind to the age of a transition and recovers the proportional prioritization of \cite{schaul2016prioritizedexperiencereplay}, up to the placement of the floor $\epsilon$. Setting $\mu = 0$ makes the difficulty term constant, so transitions are sampled purely by recency. Setting both to zero recovers uniform sampling.

Sampling transitions non-uniformly biases the training distribution, and so the solution to which the stochastic updates converge also changes. To correct this bias we use importance-sampling (IS) weights
\begin{align*}
    w_k = \left(\frac{1}{N}\cdot \frac{1}{P(k)}\right)^\nu,
\end{align*}
where $N$ is the number of transitions in the buffer. These weights fully compensate for the non-uniform probabilities $P(k)$ when $\nu=1$ and leave them uncorrected when $\nu=0$. To improve stability the weights are normalized by $1/\max_s w_s$, which ensures that the updates are always scaled downwards, and in practice $\nu$ is increased linearly from $\nu_0$ to $1$ so that the updates are unbiased by the end of training. The annealing is what makes the correction useful: RDP concentrates the updates on high error transitions and thereby inflates the gradient magnitudes, and the IS correction scales them back down. The pseudocode for RDP is presented in the prioritized update loop of Algorithm \ref{alg: train estimator}. The implementation can be found at {\small \url{https://github.com/ParamB11/repo-arl}}.

\section{Simulation Results}

\begin{table} 
    \centering
    \begin{tabular}{lcccc}
        \toprule
         & MLP & LSTM & GRU \\
        \midrule
        \# params & 8322 & 7362 & 5538 \\
        MACs & 8128 & 7616 & 5760 \\
        \bottomrule
    \end{tabular}
    \caption{Number of parameters and multiply-accumulate (MAC) operations for a forward pass of each context estimator.}
    \label{tab:model_comparison}
    \vspace{-10mm}
\end{table}

\begin{figure*}
    \centering
    \includegraphics[width=\linewidth]{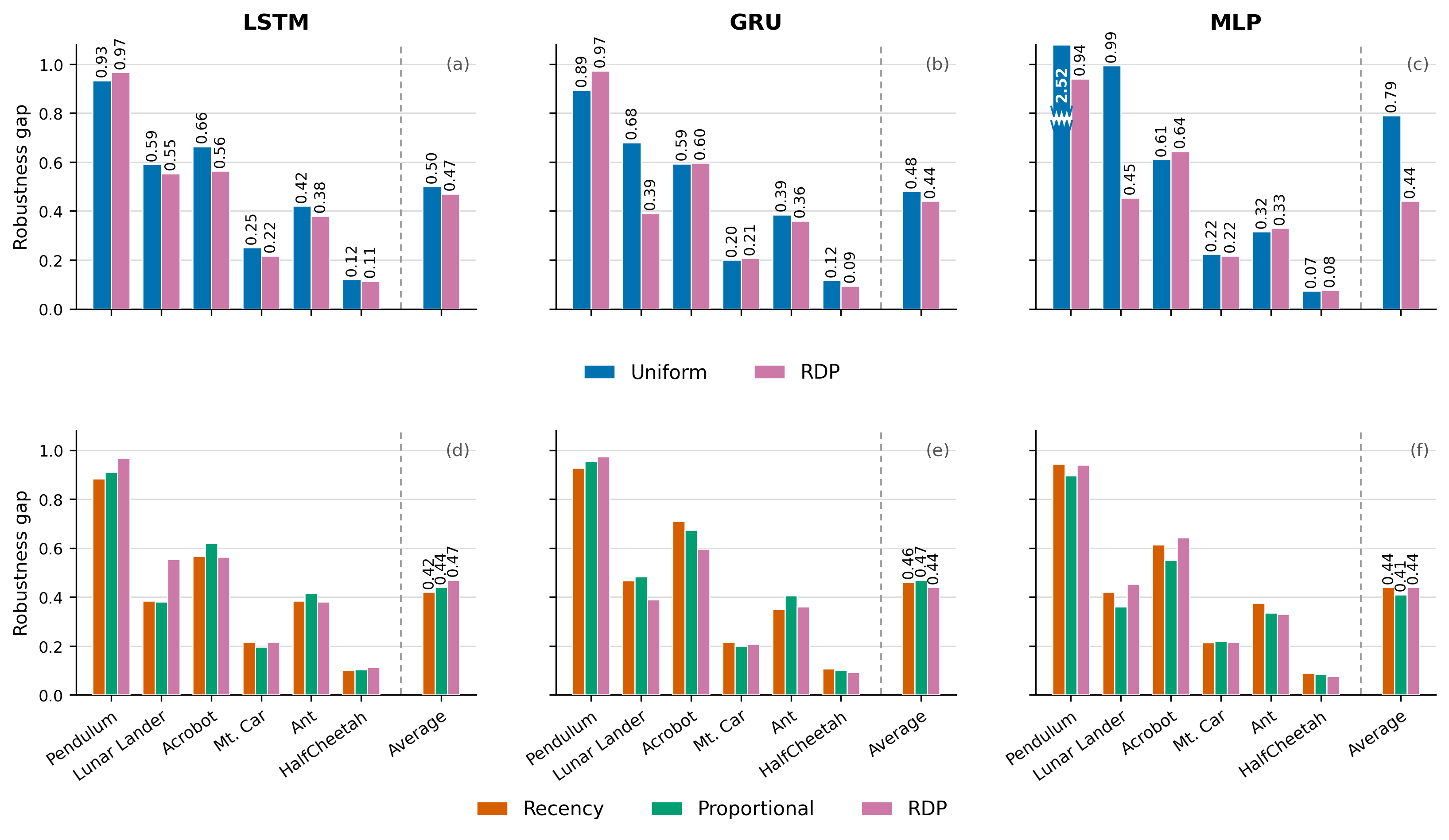}
    \caption{Robustness gap of the context estimator architectures across environments, with the \textit{Average} column reporting the mean over the six environments. The top row (a)--(c) compares uniform prioritization with RDP; the bottom row (d)--(f) compares the three non-uniform strategies, recency, proportional and RDP. Columns are architectures: LSTM (a,~d), GRU (b,~e) and MLP (c,~f). Lower is better, and each bar is labelled with the mean over 5 seeds. Prioritizing transitions improves the robustness gap over uniform prioritization, most dramatically for MLP.}
    \label{fig:robustness gap comparison}
\end{figure*}

In this section we demonstrate the effectiveness of prioritization and ablate the two complementary notions of informativeness, difficulty and recency, to understand what each contributes. We instantiate the context estimator with three architectures: a multi-layer perceptron (MLP) with hidden layers of width $(128, 32, 32)$, an LSTM and a GRU, the latter two with a hidden state of size $32$. Table \ref{tab:model_comparison} reports the number of parameters and the number of multiply-accumulate (MAC) operations in a forward pass of each architecture, the latter serving as a proxy for inference time; both are computed with the input dimension fixed to $23$ and the output dimension to $2$. The three architectures are thus matched in capacity and cost, so any difference in performance is attributable to the architecture rather than to its size.

We evaluate these architectures on six environments: Pendulum, Acrobot and Mountain Car from the classic control suite of Gym, LunarLander from Box2D, and the more challenging Ant and Halfcheetah from Brax. In each environment we vary context parameters such as gravity, length and mass.

We measure performance by the robustness gap with respect to UP-\textit{true}, the policy $K(c)$ that is handed the true context. An estimator is only as good as the policy it induces, and a perfect estimator would make $K(\phi)$ behave exactly like $K(c)$; UP-\textit{true} is therefore the natural reference point, and we report the distance to it. Let $C_{ev}$ be the set of evaluation contexts and let $J^*(c)$ be the average episode reward of UP-\textit{true} on the MDP $\M(c)$. The robustness gap of a policy $\pi$ is then
\begin{equation*}
    \max_{c\in C_{ev}} \frac{J^*(c) - J_{\pi}(c)}{|J^*(c)|},
\end{equation*}
where $J_{\pi}(c)$ is the average episode reward of $\pi$ on $\M(c)$. The metric is thus the worst-case shortfall of $\pi$ relative to UP-\textit{true} over the evaluation contexts, expressed as a fraction of the reward of UP-\textit{true}; the lower it is, the closer $\pi$ comes to UP-\textit{true}. Dividing by $|J^*(c)|$ strips out the reward scale of the individual environment, which is what makes the gaps comparable across environments: averaging the robustness gap over the six environments yields a single number with which to compare training methods.

For training, we sample 300 contexts and use them to train both the universal policy and the context estimator. Since the universal policy is obtained by running an off-the-shelf RL algorithm on the augmented state, our procedure is agnostic to the choice of that algorithm; we exercise this by using a different one in each environment, for instance DDPG in Pendulum and PPO in LunarLander. 
The context estimator takes a state-action history of length $k=4$ as input and is trained for 6 rounds, with 20k fresh transitions collected in each round. The recurrent estimators need the sampled transitions to retain their trajectory structure, whereas the MLP does not. 
Figure \ref{fig:robustness gap comparison} reports the robustness gap of each architecture under the different prioritization strategies. We refer to the vanilla procedure, which places equal weight on every collected sample, as uniform prioritization. Each bar is the mean over 5 seeds, and every strategy is granted its own tuned hyperparameters; the tuning procedure is described in Appendix \ref{sec: tune hyperparameters}.

Panels (a)--(c) compare RDP with uniform prioritization. RDP lowers the average robustness gap for all three architectures, slightly for the LSTM and the GRU but by $35$ percentage points for the MLP. The MLP is the striking case, and Pendulum shows why. There the estimator trained on uniformly sampled data collapses to a robustness gap of $2.52$, earning on its worst evaluation context a reward far below that of UP-\textit{true}. RDP brings it back to $0.94$. The benefit is not confined to this one outlier, since excluding Pendulum the MLP average still improves from $0.44$ to $0.34$. For the recurrent architectures the effect is smaller but consistent: RDP improves the LSTM on five of the six environments, Pendulum being the sole exception, and for the GRU the gain is concentrated in LunarLander, where the gap falls from $0.68$ to $0.39$.

Panels (d)--(f) separate the two notions of informativeness by placing RDP alongside recency and proportional prioritization, which use recency and difficulty in isolation. Comparing the two in isolation reveals a split along architecture. For the LSTM recency is the better of the two ($0.42$ against $0.44$), and the GRU is ordered the same way, though by a margin too slim to read much into. For the MLP the ordering reverses, and by a clearer margin than for either recurrent estimator ($0.41$ against $0.44$). We attribute this to what each estimator consumes. The LSTM and the GRU read a trajectory sequentially and are therefore sensitive to the policy that generated it, so transitions from older rounds mislead them even when those transitions are hard. The MLP sees a fixed-length window and is far less sensitive to its age, which leaves the estimator's own prediction error as the more useful signal. RDP, which blends the two notions, is the best of the three for the GRU, but it does not dominate, trailing recency for the LSTM and proportional for the MLP. The spread among the three is in any case small next to the distance from any of them to uniform prioritization, so the main conclusion is that transitions should be prioritized at all; which notion of informativeness drives the prioritization is a secondary, architecture-dependent effect.

\begin{remark}[Understanding Figure \ref{fig:robustness gap comparison}] To interpret the numbers reported in Figure \ref{fig:robustness gap comparison}, consider UP(gru) in the LunarLander environment under RDP and uniform prioritization. Its robustness gap is $0.39$ under RDP and $0.68$ under uniform prioritization. The first value says that on its worst evaluation context UP(gru) trained with RDP earns an episode reward $39\%$ below that of the best policy, UP-\textit{true}, and the second that the same estimator trained with uniform prioritization falls $68\%$ below UP-\textit{true}. RDP therefore closes $29$ percentage points of the worst-case shortfall.
\end{remark}

\begin{table}
    \centering
    \begin{tabular}{lcc}
        \toprule
        Architecture & $(\mu, \nu)$ & $\lambda$ \\
        \hline
        LSTM & $(0.6, 0.5)$ & 0.3 \\
        GRU & $(0.8, 0.7)$ & 0.3 \\
        \bottomrule
    \end{tabular}
    \caption{Hyperparameters of RDP selected by the two-phase procedure for the LSTM and the GRU context estimators.}
    \label{tab: selected hyperparameters}
\end{table}

\begin{table*}[t]
    \centering
    \begin{tabular}{lccccccc}
        \toprule
        & \multicolumn{3}{c}{Pendulum} & \multicolumn{3}{c}{LunarLander} & \\
        \cmidrule(lr){2-4} \cmidrule(lr){5-7}
        Hyperparameter & g & l & (g, l) & GRAVITY\_X & GRAVITY\_Y & (GRAVITY\_X, GRAVITY\_Y) &  Average\\
        \hline
        $(\mu,\nu)=(0.4, 0.4)$ & 0.75 $\pm$ 0.28 & 0.95 $\pm$ 0.27 & 0.99 $\pm$ 0.09 & 0.35 $\pm$ 0.05 & 0.24 $\pm$ 0.16 & 0.49 $\pm$ 0.03 & \textbf{0.63} \\
        $(\mu,\nu)=(0.6, 0.5)$ & 0.91 $\pm$ 0.16 & 0.99 $\pm$ 0.31 & 1.13 $\pm$ 0.30 & 0.66 $\pm$ 0.10 & 0.15 $\pm$ 0.06 & 1.03 $\pm$ 0.69 & 0.81 \\
        $(\mu,\nu)=(0.8, 0.7)$ & 0.77 $\pm$ 0.20 & 0.90 $\pm$ 0.24 & 1.69 $\pm$ 0.45 & 0.54 $\pm$ 0.07 & 0.29 $\pm$ 0.01 & 0.54 $\pm$ 0.13 & 0.79 \\
        \bottomrule

    \end{tabular}
    \caption{Phase one of tuning RDP for the MLP context estimator: sweeping $(\mu, \nu)$ with the decay rate fixed at $\lambda=0.0$, scored by the robustness gap on Pendulum and LunarLander. Setting $(\mu, \nu)=(0.4, 0.4)$ leads to the best average robustness gap.}
    \label{tab: tuning hyperparameters}
\end{table*}

\begin{table*}[t]
    \centering
    \begin{tabular}{lccccccc}
        \toprule
        & \multicolumn{3}{c}{Pendulum} & \multicolumn{3}{c}{LunarLander} & \\
        \cmidrule(lr){2-4} \cmidrule(lr){5-7}
        Hyperparameter & g & l & (g, l) & GRAVITY\_X & GRAVITY\_Y & (GRAVITY\_X, GRAVITY\_Y) &  Average\\
        \hline
        $\lambda=0.1$ & 0.68 $\pm$ 0.22 & 0.78 $\pm$ 0.05 & 1.38 $\pm$ 0.47 & 0.57 $\pm$ 0.13 & 0.11 $\pm$ 0.02 & 0.72 $\pm$ 0.25 & 0.71 \\
        $\lambda=0.2$ & 0.74 $\pm$ 0.13 & 0.89 $\pm$ 0.19 & 1.19 $\pm$ 0.27 & 0.62 $\pm$ 0.18 & 0.13 $\pm$ 0.05 & 0.61 $\pm$ 0.04 & \textbf{0.70} \\
        $\lambda=0.3$ & 0.80 $\pm$ 0.17 & 0.80 $\pm$ 0.15 & 1.20 $\pm$ 0.27 & 0.67 $\pm$ 0.20 & 0.10 $\pm$ 0.02 & 0.81 $\pm$ 0.36 & 0.73 \\
        \bottomrule

    \end{tabular}
    \caption{Phase two of tuning RDP for the MLP context estimator: sweeping the decay rate $\lambda$ with $(\mu, \nu)$ fixed at $(0.4, 0.4)$, the pair selected in phase one. Setting $\lambda=0.2$ leads to the best average robustness gap.}
    \label{tab: tuning decay}
\end{table*}

\section{Conclusion}
We studied the problem of adapting to unseen environments, formalized in the Contextual MDP framework, where an adaptive policy is assembled from a universal policy and a context estimator trained over several rounds of data collection. The buffer that this procedure fills is stratified by age, and sampling it uniformly spends the limited capacity of the estimator on trajectories gathered by estimators it has since outgrown. We proposed Recency Decayed Prioritization, which samples a transition according to both the error the estimator currently makes on it and the number of rounds elapsed since it was collected, decaying old experience geometrically rather than discarding it so that the diversity of the early rounds is retained.

On six Gym and Brax environments, RDP lowers the worst-case robustness gap for all three context estimators considered, by 35 percentage points for the MLP and by 3--4 points for the LSTM and the GRU. Separating the two priority signals shows that their relative value depends on the architecture: the recurrent estimators, which consume whole trajectories and are therefore sensitive to the policy that generated them, benefit more from recency, whereas the MLP, which sees a fixed-length window, benefits more from difficulty. The margins among the non-uniform strategies are in any case small next to the margin separating all of them from uniform sampling, which suggests that the choice of priority signal matters less than the decision to prioritize at all. A natural next step is to adapt the decay rate over the course of training rather than fixing it in advance, and to ask how far the scheme carries over to settings in which no ground-truth context is available for supervision.

\bibliography{references}

\appendix

\section{Tuning hyperparameters}
\label{sec: tune hyperparameters}

In this appendix, we present the procedure followed to tune the hyperparameters of RDP. The hyperparameters to be tuned are the difficulty exponent $\mu$, the importance sampling exponent $\nu$ and the per-round decay rate $\lambda$. A joint sweep over all three is expensive, so we tune them in two phases. In the first phase we fix $\lambda=0.0$, which switches the recency term off and leaves the difficulty term and its importance sampling correction as the only active ingredients, and we sweep $(\mu, \nu)$ over $\{(0.4, 0.4), (0.6, 0.5), (0.8, 0.7)\}$. In the second phase we fix $(\mu, \nu)$ to the pair selected in the first phase and sweep the decay rate $\lambda$ over $\{0.1, 0.2, 0.3\}$. Both phases select the setting that gives the best robustness gap averaged over Pendulum and LunarLander. The robustness gap on these two environments changes significantly across prioritization strategies for all the architecture choices, and so they provide a clear signal for tuning. We run the two phases separately for each architecture. Table \ref{tab: selected hyperparameters} reports the values selected for the LSTM and the GRU, and the remainder of the appendix reports the two sweeps for the MLP context estimator in detail.

Table \ref{tab: tuning hyperparameters} reports the first phase. The pair $(\mu, \nu) = (0.4, 0.4)$ attains the best average robustness gap of $0.63$, ahead of $0.81$ and $0.79$ for the two larger settings, so we carry it into the second phase. Table \ref{tab: tuning decay} reports the second phase. The three decay rates are close to one another, and $\lambda = 0.2$ is the best of them with an average robustness gap of $0.70$. We therefore use $(\mu, \nu, \lambda) = (0.4, 0.4, 0.2)$ for the MLP context estimator.

\end{document}